\ifdefined\pdfminorversion\pdfminorversion=7\relax\fi
\documentclass[conference]{IEEEtran}
\usepackage{times,amsmath,amsfonts,graphicx}

\usepackage[numbers]{natbib}
\usepackage{multicol}
\usepackage{xcolor}
\usepackage{etoolbox,capt-of}
\usepackage[bookmarks=true,hidelinks]{hyperref}

\definecolor{affiliationColor}{HTML}{39596C}
\newcommand{\authorhref}[3]{%
  \href{#1}{\rmfamily\mdseries\color{black}#2\textsuperscript{#3}}}
\newcommand{\affiliation}[3]{%
  \href{#2}{\rmfamily\normalsize\color{affiliationColor}\textsuperscript{#1}#3}}

\newcommand{\overview}{%
\begin{center}
\includegraphics[width=\textwidth]{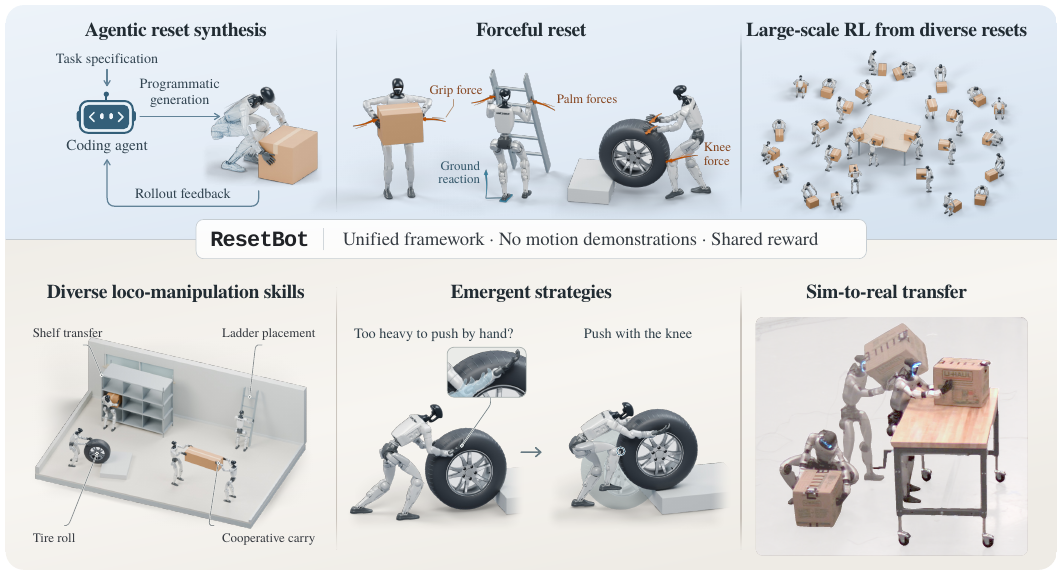}
\captionof{figure}{\texttt{ResetBot} uses reinforcement learning (RL) to train goal-conditioned humanoid policies from agent-generated forceful resets.}
\label{fig:overview}
\end{center}}
\makeatletter
\apptocmd\@maketitle{\overview\par}{}{}
\makeatother

\hypersetup{
  pdftitle={Mimic-Free Humanoid Loco-Manipulation via Agentic Reset Synthesis},
  pdfauthor={Yifan Lin, Bowen Li, Ziyong Ma, Patrick Yin, Wenshan Wang, Sebastian Scherer},
  pdfsubject={arXiv preprint},
  pdfkeywords={Robot Learning: Reinforcement Learning, Humanoid \& Walking Robots, Grasping \& Manipulation}
}

\begin{document}

\title{Mimic-Free Humanoid Loco-Manipulation \\
via Agentic Reset Synthesis}
\author{%
    \authorhref{https://www.yifanl.com/}{Yifan Lin}{1,2},
    \authorhref{https://jaraxxus-me.github.io/}{Bowen Li}{1},
    \authorhref{https://ziyongma.github.io/}{Ziyong Ma}{1},
    \authorhref{https://patrickyin.me/}{Patrick Yin}{3},
    \authorhref{http://www.wangwenshan.com/}{Wenshan Wang}{1},
    \authorhref{https://www.ri.cmu.edu/ri-faculty/sebastian-scherer/}{Sebastian Scherer}{1}\\
    \affiliation{1}{https://www.cmu.edu/}{Carnegie Mellon University}\quad
    \affiliation{2}{https://www.utoronto.ca/}{University of Toronto}\quad
    \affiliation{3}{https://www.washington.edu/}{University of Washington}%
}

\maketitle
\setcounter{figure}{1}


\begin{abstract}
Learning humanoid loco-manipulation often relies on task-specific motion references and imitation-based training.
Collecting or generating these references is costly, and generalizing to diverse start and goal configurations may require strategies beyond those demonstrated.
Initializing reinforcement learning from diverse intermediate task states offers a way to explore alternative strategies in simulation.
We hypothesize that when learning contact-rich skills on high-degree-of-freedom robots, the benefit of diverse resets depends on the range of intermediate interactions the robot can sustain as the policy takes control.
We propose \texttt{ResetBot}, an agentic approach to learning goal-conditioned whole-body skills without task-specific motion references.
At its core, \emph{agentic reset synthesis} uses a coding agent to generate and validate \emph{forceful resets} across the task's operating envelope.
Each reset restores actuator targets and low-level controller history alongside the physical state of the robot and scene, preserving the effort needed to sustain load-bearing contacts.
From these states, the policy explores in Cartesian space using a frozen behavior foundation model as a balance prior.
Across diverse humanoid loco-manipulation tasks, we train policies with a shared reward.
We evaluate \texttt{ResetBot} against baselines and study its learning dynamics.
We further assessed sim-to-real transfer of the learned policy on a physical humanoid.

Project website: \url{https://www.yifanl.com/ResetBot/}.
\end{abstract}

\IEEEpeerreviewmaketitle

\section{Introduction}

Goal-conditioned reinforcement learning (RL) trains a single policy to reach a range of desired outcomes by conditioning its actions on both the current state and the goal~\cite{schaul2015uvfa}.
In robotics, high-level planners can compose such policies as reusable skills to solve long-horizon tasks~\cite{silver2023skills}.
As the range of starts and goals broadens, the same skill may require distinct strategies.
Discovering these diverse strategies is particularly challenging in humanoid loco-manipulation (Fig.~\ref{fig:overview}), where progress requires coordinated whole-body motion under kinematic, balance, and contact constraints~\cite{dao2024box,he2026ultra}.

Tracking task-specific motion references has been the norm in humanoid loco-manipulation, providing dense supervision for whole-body coordination~\cite{liao2026beyondmimic,peng2018deepmimic,weng2025hdmi}.
Hybrid imitation methods combine motion tracking with goal-directed RL~\cite{wang2026gfr}, while counterfactual video generation can extend a small set of demonstrations to interactions with new objects~\cite{wang2026prism}.
This broadens the range of objects on which a demonstrated skill can be trained, but a change in the start or goal may also call for a different whole-body strategy.
Obtaining reference motions that cover such variation remains costly.
To the best of our knowledge, few prior work has demonstrated goal-conditioned RL across diverse humanoid loco-manipulation tasks and start--goal configurations using a shared reward and no task-specific demonstrations or reference motions.

Motivated by this gap, we center our work on the following question: \emph{How can goal-conditioned RL scale to contact-rich skills on high-degree-of-freedom robots without requiring a new motion reference for each task?}
One promising direction is to vary where training episodes begin.
In tabletop manipulation, \texttt{OmniReset} learns multistage skills from diverse intermediate states with a shared reward and no demonstrations~\cite{yin2026omnireset}.
In humanoid loco-manipulation, VIRAL initializes episodes from teleoperated trajectories, exposing the policy to stages it would rarely reach on its own~\cite{he2026viral}.
This suggests that part of the value of a demonstration lies in the interactions it makes available for practice.

When initial states are synthesized directly, geometric coverage can overstate the range of interactions available for practice.
\textbf{We hypothesize that the benefit of diverse resets for goal-conditioned RL depends on the range of intermediate interactions the robot can sustain at the start of exploration.}
In humanoid loco-manipulation, this predicts that preserving the effort needed to maintain balance and support contact loads will improve goal-reaching success even when training covers the same robot and object configurations.
If this hypothesis holds, a shared RL training procedure could learn diverse whole-body skills from interactions synthesized in simulation, without the cost of collecting and retargeting motion demonstrations for each new task.

\begin{figure*}[!t]
\centering
\includegraphics[width=\textwidth]{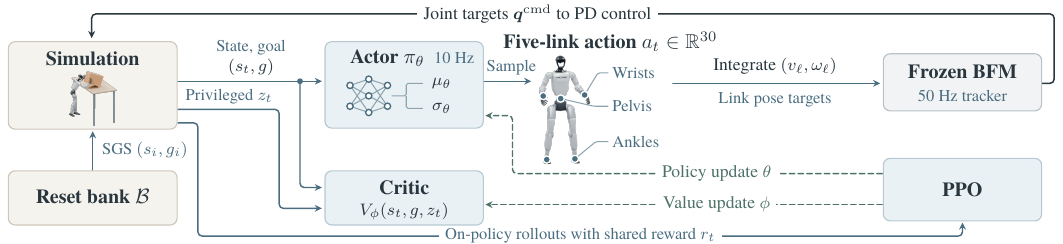}
\caption{Learning framework and command interface of \texttt{ResetBot}. Proximal policy optimization (PPO) trains an asymmetric actor--critic on rollouts initialized by success-guided sampling (SGS) from the reset bank. The actor commands Cartesian velocities for five body links. A frozen behavior foundation model (BFM) tracks the resulting pose targets and supplies joint targets for proportional--derivative (PD) control.}
\label{fig:ars-method}
\end{figure*}

To this end, we introduce \texttt{ResetBot}, an agentic approach to learning goal-conditioned whole-body skills.
Through \emph{agentic reset synthesis}, a coding agent generates and validates \emph{forceful resets} across the task's operating envelope.
These resets preserve actuator effort at initialization so that the humanoid can sustain load-bearing contacts as the policy takes control.
A frozen behavior foundation model (BFM) then supplies a balance prior, helping the humanoid maintain stability as the policy explores goal-directed motions in Cartesian space (Fig.~\ref{fig:ars-method})~\cite{zeng2026scalebfm}.
We train policies for diverse humanoid loco-manipulation tasks with a shared reward.
In simulation, we compare \texttt{ResetBot} with baselines on success rate, sample efficiency, and state-space coverage.
We further assessed sim-to-real transfer of the learned policy on a physical humanoid.

\section{Related Work}

\noindent\textbf{Motion guidance for goal-conditioned humanoid skills.}
In motion-guided RL, tracking a reference trajectory provides dense supervision for whole-body coordination~\cite{liao2026beyondmimic,peng2018deepmimic}. For loco-manipulation, these references can be obtained by retargeting human--object interactions reconstructed from video~\cite{wang2026prism,weng2025hdmi}.
To give the policy more freedom to adapt to a goal, adversarial and hybrid imitation methods use motion priors that reward behaviors consistent with a demonstrated repertoire~\cite{peng2021amp,wang2026hil}.
Recent work retains motion supervision during training while allowing goals to be specified independently at deployment, either by training jointly on imitation and goal-reaching tasks~\cite{wang2026gfr} or by fine-tuning a distilled tracker to follow sparse goal commands~\cite{he2026ultra}.
However, learning across diverse starts and goals remains challenging when task-specific reference motions are unavailable or when reaching the goal requires a strategy substantially different from those demonstrated.

\noindent\textbf{State initialization for policy learning.}
Sampling intermediate states from a reference motion allows a policy to practice later stages of a skill before it can execute the preceding stages~\cite{peng2018deepmimic}.
In manipulation, both retargeted human hand--object configurations and snapshots of teleoperated humanoid rollouts have served as episode starts for task-driven exploration~\cite{dan2026xreset,he2026viral}.
Procedural resets extend this principle to tasks without demonstrations by sampling configurations across stages of manipulation~\cite{yin2026omnireset}.
In physics-based character animation, initializing from successful simulation rollouts helps recover contacts lost when resetting to a motion-capture frame~\cite{xu2025intermimic}.
For floating-base humanoids, learning from diverse stances and grasps requires sustaining contact loads and maintaining balance when control resumes.

\noindent\textbf{Language models for robot skill acquisition.}
Language models can guide skill learning by generating reward functions~\cite{ma2024eureka}.
For humanoid control, they can propose sequences of interactions that a trajectory optimizer converts into whole-body tracking references~\cite{taouil2026motiondisco}, or generate a nominal motion together with directional force and compliance requirements for its execution~\cite{wang2026kpi}.
Code-as-policy approaches encode the skill directly in a closed-loop program that a coding agent refines using execution feedback~\cite{choi2026hugo}.
In this work, we explore an alternative strategy in which the agent writes reset generators for different stages of a skill. These resets specify where exploration begins, leaving the policy free to learn its own strategy for reaching the goal under a fixed task reward.

\section{Problem Formulation}
\label{sec:problem}

\noindent\textbf{Environment modelling.}
We model each skill as a fully observable, goal-conditioned Markov decision process (MDP) $\mathcal M=\langle\mathcal S,\mathcal A,\mathcal G,P,r,\rho_{\rm task},\gamma\rangle$~\cite{wang2026hil,wang2026gfr}, with state, action, and goal spaces $\mathcal S,\mathcal A,\mathcal G$, closed-loop transition kernel $P(\cdot\mid s_t,a_t)$, reward $r(s_t,a_t,g)$, and discount factor $\gamma\in(0,1)$. For admissible start--goal pairs $(s_0,g)\sim\rho_{\rm task}$, we seek a single policy $\pi_\theta(\cdot\mid s_t,g)$ that drives the system from $s_0$ into the goal region $G_g\subseteq\mathcal S$. In our tasks, $G_g$ comprises states in which the object pose lies within the prescribed tolerances of $g$.

\noindent\textbf{State representation.}
The state $s_t=(x_t,c_t)$ comprises the physical state $x_t$ of the robot and scene and the internal state $c_t$ of the low-level controller. At deployment, we represent $x_t$ using joint angles and velocities, the gravity direction in the base frame, wrist positions from forward kinematics, and estimates of the floating base and object poses and their linear and angular velocities. The controller state $c_t$ includes joint targets and recent proprioceptive measurements and actions.

\section{Method}
\label{sec:method}

\texttt{ResetBot} builds on two insights for learning loco-manipulation strategies from intermediate states (Fig.~\ref{fig:ars-method}). First, sustaining a load-bearing contact at reset requires actuator effort consistent with the contact configuration. Through \emph{agentic reset synthesis}, a coding agent generates and validates diverse \emph{forceful resets} that preserve this effort as the policy takes control. Second, exploration from these interactions requires coordinated whole-body motion. A frozen BFM tracks commands for five body links, providing a balance prior for goal-directed exploration in Cartesian space.

\subsection{Forceful resets}
\label{sec:forceful}

Resetting the environment at different stages of a skill lets the policy explore from intermediate states before it has learned to reach them.

\begin{figure}[!ht]
\centering
\includegraphics[width=\columnwidth]{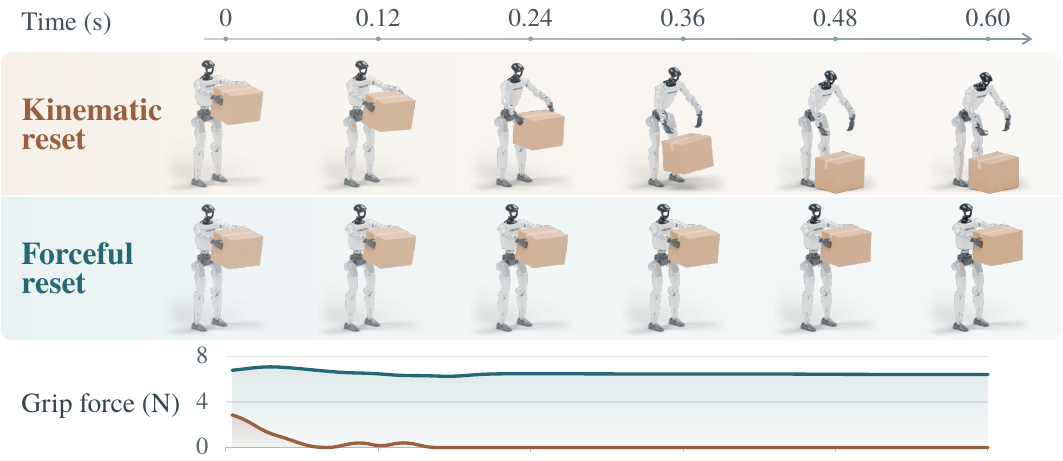}
\caption{Forceful vs.\ kinematic resets. Both simulations start from identical poses and velocities. The forceful reset preserves actuator preload and sustains the grasp, while the box slips after the kinematic reset.}
\label{fig:reset-handoff}
\end{figure}

A forceful reset restores the physical state $x_0$ of the robot and scene together with the low-level controller state $c_0$ needed to preserve actuator effort as simulation resumes under policy control (Fig.~\ref{fig:reset-handoff}). The stored joint-target offsets establish the initial preload, and the history of measurements and actions conditions the tracker's first update.

For joint angles $\boldsymbol q$, targets $\boldsymbol q^{\rm cmd}$, and diagonal PD gains $K_p,K_d$, the joint torques before saturation are
\begin{equation}
 \boldsymbol\tau=K_p(\boldsymbol q^{\rm cmd}-\boldsymbol q)-K_d\dot{\boldsymbol q}.
 \label{eq:preload}
\end{equation}
The simulator resolves contact forces as dynamics resume. In the illustrated bimanual grasp, setting $\boldsymbol q^{\rm cmd}=\boldsymbol q$ at rest removes the grip preload, resulting in the object slipping between the palms and falling. Restoring the joint-target offsets maintains inward pressure at both palms so that friction supports the object's weight as the policy takes control.

\subsection{Agentic reset synthesis}

Constructing forceful resets by hand is laborious because each whole-body configuration requires compatible contacts and actuator preloads. Given the task specification and the robot and scene assets in a simulation sandbox, a coding agent synthesizes reset programs that construct load-bearing configurations directly or sample them from short simulated interactions. At a given object pose, these programs can generate distinct stances, grasps, and load distributions.

To ensure state-space coverage, we require at least $N_{\min}$ distinct validated resets in each target voxel within the task's operating envelope. We denote the finite set of target voxels by $\mathcal V_\Delta$, where $\Delta$ gives the voxel width along each axis. Starting from each candidate $s_i=(x_i,c_i)$, we check that the simulation respects physical limits over one policy interval under a zero link-velocity command. The reset program pairs each accepted state with a goal from the task specification that is admissible in the sampled scene, such as a target pose on the sampled tabletop. A physical reset can be paired with several such goals. Each pairing is a distinct entry in the reset bank $\mathcal B=\{(s_i,g_i)\}_{i=1}^N$. With $\boldsymbol p_i$ denoting the world-frame position of the tracked body at reset, the coverage criterion is
\begin{equation}
 \min_{V\in\mathcal V_\Delta}
 \bigl|\{s_i \mid (s_i,g_i)\in\mathcal B,\ \boldsymbol p_i\in V\}\bigr|
 \geq N_{\min}.
 \label{eq:reset-coverage}
\end{equation}
After each validation round, the agent revises its generators to target voxels with fewer than $N_{\min}$ accepted states and repeats the coverage check.

\subsection{Structured exploration in Cartesian space}

Even from a forceful reset, a reach or a step requires coordinated joint motion sustained over successive control updates. Such motions are unlikely to arise from independent joint perturbations early in training, limiting opportunities to observe progress toward the goal.

Inspired by Workhorse's five-link interface~\cite{hu2026workhorse}, we define the action $a_t\in\mathbb R^{30}$ in terms of the Cartesian velocities of the pelvis, both wrists, and both ankles (Fig.~\ref{fig:ars-method}). Each six-dimensional block commands a world-frame linear velocity $v_\ell$ and angular velocity $\omega_\ell$ for one link $\ell$. Starting from the measured link pose $(p_\ell^0,R_\ell^0)$, the target position and orientation at elapsed time $u$ are
\begin{equation}
 p_\ell(u)=p_\ell^0+u v_\ell,\quad
 R_\ell(u)=\exp(u[\omega_\ell]_\times)R_\ell^0 ,
 \label{eq:link-command}
\end{equation}
where $[\omega_\ell]_\times$ is the cross-product matrix of $\omega_\ell$. To provide a prior for balance, we use a frozen BFM pretrained for whole-body motion tracking~\cite{zeng2026scalebfm} to convert these five link targets into the joint-position commands $\boldsymbol q^{\rm cmd}$ of Eq.~\eqref{eq:preload}.

To explore through this interface, the actor samples a five-link velocity command at each decision from a diagonal Gaussian conditioned on the state $s_t$ and goal $g$,
\begin{equation}
 a_t=\mu_\theta(s_t,g)+\sigma_\theta(s_t,g)\odot\epsilon_t,
 \qquad \epsilon_t\sim\mathcal N(0,I_{30}),
 \label{eq:exploration}
\end{equation}
where $\mu_\theta$ and $\sigma_\theta$ are the predicted mean and standard deviation vectors, and $\odot$ denotes elementwise multiplication.

\begin{figure*}[!t]
\centering
\includegraphics[width=\textwidth]{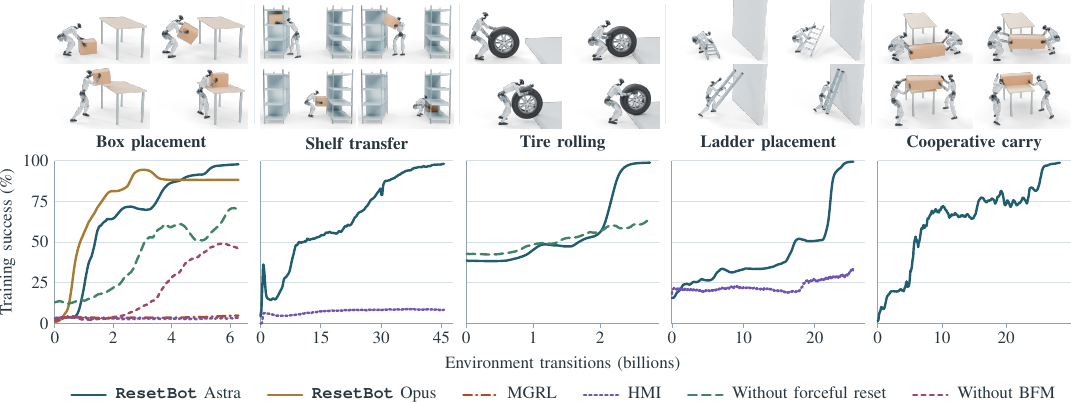}
\caption{Training success of \texttt{ResetBot} and two baselines, motion-guided reinforcement learning (MGRL) and hybrid motion imitation (HMI). Ablations omit forceful resets or the behavior foundation model (BFM). Each sequence shows one rollout. Curves show trailing means over up to 25 updates.}
\label{fig:task-comparison}
\end{figure*}

\subsection{Reward and policy learning}

High-quality exploration in Cartesian space allows us to use a single goal-conditioned reward across tasks. The reward favors reaching and maintaining the commanded object pose, leaving the contact sequence to the policy. The decision reward $r_t=\sum_k r_{t,k}$ sums the tracker intervals executed under $a_t$. Each interval of duration $\Delta t$ contributes
\begin{equation}
 \begin{aligned}
 r_{t,k}={}&\Delta t\Bigl[\underbrace{\bar{\iota}_g}_{\text{time at goal}}
   +\underbrace{\tfrac{w_g}{2}
      \big(e^{-d_p/\ell_p}+e^{-d_R/\ell_R}\big)}_{\text{object pose}}\\
 &+\underbrace{w_b(1-\iota_g)
   \big\langle 1-\tanh(d_h/\ell_h)\big\rangle_h}_{\text{hand approach}}\\
 &-\underbrace{\lambda_u\|u_t\|^2}_{\text{command}}
   -\underbrace{\lambda_\Delta\|u_t-u_{t-1}\|^2}_{\text{command change}}\\
 &-\underbrace{\lambda_v\langle\dot q_j^2\rangle_j}_{\text{joint speed}}\Bigr]
   -\underbrace{w_f\,\mathbf{1}_{\rm fail}}_{\text{failure}} .
 \end{aligned}
 \label{eq:reward}
\end{equation}
The fraction of the interval spent in $G_g$ is $\bar{\iota}_g$, and $\iota_g$ indicates goal satisfaction at its end. The pose errors $d_p$ and $d_R$ measure translation and rotation relative to the goal. The hand-approach term averages $1-\tanh(d_h/\ell_h)$ over palms, where $d_h$ is the distance from palm $h$ to the object center. We regularize the normalized five-link command $u_t$ and joint velocities $\dot q_j$.

At the start of each episode, we sample a reset--goal pair $(s_i,g_i)$ from the bank using success-guided sampling (SGS)~\cite{zhang2026sgs}, which favors pairs with intermediate empirical success rates. Let $w_i$ denote the sampling probability of pair $i$. We use proximal policy optimization (PPO)~\cite{schulman2017ppo} to maximize the expected discounted return under this reset distribution,
\begin{equation}
 J_w(\theta)=\sum_{i=1}^N w_i\,\mathbb{E}_{\pi_\theta,P}\!
 \left[\sum_{t=0}^{\infty}\gamma^t r_t\,\middle|\,s_0=s_i,\ g=g_i\right],
 \label{eq:return}
\end{equation}
where rewards after terminal failure are zero.

We use the asymmetric actor--critic architecture shown in Fig.~\ref{fig:ars-method}. The actor conditions on the state $s_t$ and the commanded goal $g$. To estimate the return during training, the critic $V_\phi(s_t,g,z_t)$ also receives privileged simulator information $z_t$, including ground-truth kinematics, mass, and friction.

\section{Experiments}

We design our experiments around four questions.
\begin{enumerate}
  \item How does \texttt{ResetBot} compare with motion-guided baselines across loco-manipulation tasks?
  \item How do forceful initialization and the BFM control interface affect sample efficiency?
  \item How does the spatial coverage of synthesized resets compare with that of reference motions generated by the same coding agent?
  \item How well does a policy trained with \texttt{ResetBot} transfer from simulation to a physical humanoid?
\end{enumerate}

\subsection{Experimental setup}

\noindent\textbf{Tasks and evaluation.}
Across five tasks, including cooperative carry with two humanoids, we train one policy per variant with a shared reward and training procedure. Fig.~\ref{fig:task-comparison} reports the fraction of episodes reaching $G_g$ within 16\,s under each method's training distribution, using one seed per condition.

\noindent\textbf{Implementation details.}
Our policy runs at 10\,Hz with a frozen ScaleBFM-M tracker~\cite{zeng2026scalebfm} at 50\,Hz. We train on up to 32 NVIDIA H200 GPUs with 32,768 environments per GPU. Each \texttt{ResetBot} PPO update collects 32 policy decisions per environment ($\gamma=0.99$, GAE $\lambda=0.95$). All tasks use Eq.~\eqref{eq:reward} with $(w_g,w_b,w_f)=(0.1,0.1,10)$, $\ell_p=\ell_h=1$\,m and $\ell_R=1$\,rad.

\subsection{Policy learning across tasks}

\noindent\textbf{Motion-guided baselines.}
Motion-guided reinforcement learning (MGRL)~\cite{peng2018deepmimic} initializes episodes from reference frames and rewards motion tracking. Hybrid motion imitation (HMI)~\cite{wang2026gfr} uses MGRL in half the environments. The other half use only the task reward and sample start--goal pairs independently of the references.

\noindent\textbf{Learning without motion guidance.}
The \texttt{ResetBot} runs with Astra exceed 97\% training success on all five tasks (Fig.~\ref{fig:task-comparison}). On box placement, \texttt{ResetBot} first reaches 90\% success after 4.5 billion transitions with Astra and 2.7 billion with Opus. At 6.3 billion transitions, success is 97.8\% with Astra, 88.2\% with Opus, 4.9\% with MGRL and 3.5\% with HMI. On shelf transfer and ladder placement, HMI reaches 8.5\% and 32.3\%, respectively, compared with 98.1\% and 99.4\% for \texttt{ResetBot} with Astra.

\noindent\textbf{Forceful resets and Cartesian exploration.}
We generate separate kinematic reset banks for box placement and tire rolling. On box placement, \texttt{ResetBot} with Astra reaches 50\% success in less than half as many transitions as the kinematic variant (1.38 vs.\ 3.07 billion). With forceful resets and direct joint control in place of the BFM, success peaks at 49.0\%. On tire rolling, success reaches 98.8\% with forceful resets and 65.0\% with kinematic resets.

\begin{figure}[!htb]
\centering
\includegraphics[width=\columnwidth]{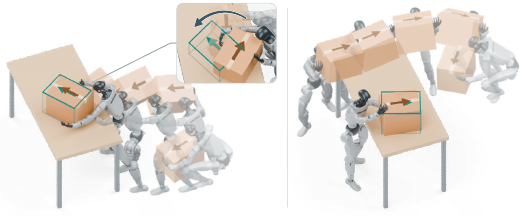}
\caption{Diverse box-placement strategies. The humanoid rotates the box on the tabletop (left) or carries it around the table before placement (right). Teal outlines mark the goal poses.}
\label{fig:diverse-strategies}
\end{figure}

\noindent\textbf{Diverse strategies within one policy.}
A single box-placement policy exhibits both strategies illustrated in Fig.~\ref{fig:diverse-strategies}. For one start--goal pair, the humanoid sets the box down, then rotates it to the commanded orientation while the tabletop supports its weight. For another, it carries the box around the table and places it from the opposite side. The shared reward leaves the route and contact sequence to the policy.

\subsection{Spatial coverage of synthesized resets}

\begin{figure}[!htb]
\centering
\includegraphics[width=\columnwidth]{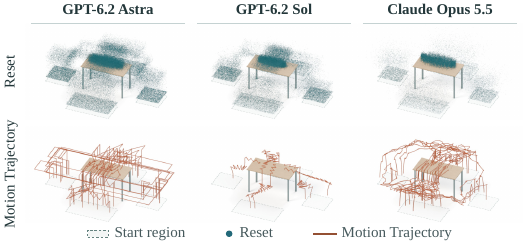}
\caption{Box-center coverage in agent-generated resets and motion trajectories.}
\label{fig:box-synthesis-coverage}
\end{figure}

We compare reset and motion synthesis for diverse box placement using GPT-6.2 Astra and Sol with Codex and Claude Opus~5.5 with Claude Code. Given the same task specification, the three agents generate markedly different reference motions (Fig.~\ref{fig:box-synthesis-coverage}). Astra tends to separate lifting from horizontal transport, Sol concentrates its trajectories near a few starts, and Opus traces broader arcs around the table.

Across all three agents, the reference trajectories leave substantial portions of the start regions unexplored. With independent reset synthesis, each agent produces a relatively uniform spread of box positions throughout the four start regions around the table.

During motion synthesis, we frequently observed violations of joint limits and other kinematic constraints in candidate trajectories. Correcting these violations required repeated revisions and prolonged synthesis. The final reference trajectories satisfied these constraints, though they often contained slow movements punctuated by abrupt changes in pose. Independent resets let the agent cover a region without constructing a feasible trajectory through it, leaving RL to discover how to reach the goal.

\subsection{Transfer to a physical humanoid}

\begin{figure*}[!t]
\centering
\includegraphics[width=\textwidth]{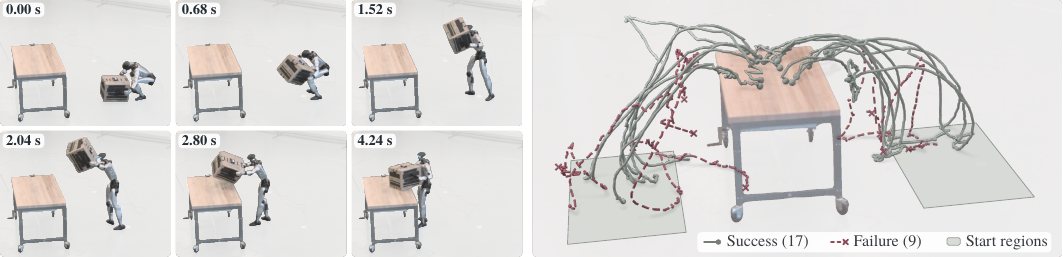}
\caption{Box placement on a Unitree G1. The six frames (left) show one rollout from a fixed camera, with time measured from the first frame. Each path (right) traces the center of the box base in one of 26 evaluation trials. The robot succeeded in 17 trials (65.4\%).}
\label{fig:hardware-results}
\end{figure*}

We deploy the simulation-trained policy on a Unitree G1 to lift a box from the floor to a commanded pose on the tabletop. The policy combines onboard proprioception with pelvis and box poses from motion capture. We specify each goal relative to the measured table pose. The policy succeeds in 17 of 26 trials (65.4\%), with successful placements from both sides of the table (Fig.~\ref{fig:hardware-results}). Most failures involved a failed grasp at pickup or loss of grip during transport. In the latter cases, insufficient hand--box friction appeared to allow the box to tilt beyond the range observed in simulation, exposing the policy to out-of-distribution states.

\section{Discussion}

\noindent\textbf{Limitations.}
Reliable sim-to-real transfer remains the main limitation. We suspect that the low-level BFM tracker responds differently under load on hardware. The high-level policy may learn to compensate for systematic tracking errors in simulation. If those errors change on hardware, the same corrections may destabilize the grasp.

\noindent\textbf{Conclusion.}
We presented \texttt{ResetBot}, which uses agentic reset synthesis to learn humanoid loco-manipulation skills without task-specific motion references. With a shared reward, \texttt{ResetBot} learned five skills in simulation and transferred box placement to a physical humanoid. Our preliminary experiments show that forceful resets accelerate learning relative to kinematic resets and that a single policy learns distinct strategies across start--goal configurations. These findings support our hypothesis that the benefit of diverse resets depends on the interactions the robot can sustain as exploration begins. 

\section*{Acknowledgments}
This work was supported by ABCI 3.0, which is provided by AIST and AIST Solutions. This work was supported by Fujitsu under agreement number OSP00020653. This work was supported by a hardware grant from NVIDIA. This work used Bridges-2 at Pittsburgh Supercomputing Center through allocation cis220039p from the ACCESS program.

The authors thank Prof.~Guanya Shi for insightful discussions and feedback, Zihan Wang and Haoyang Weng for open-sourcing the model weights, training and real-robot deployment code that enabled the initial development of our system.

We also wish to express sincere gratitude to our two Unitree G1 humanoid robots for their perseverance and unwavering support throughout our experiments.

\bibliographystyle{plainnat}
\bibliography{references}

\end{document}